\documentclass[11pt,letterpaper]{article}
\usepackage[margin=1.05in]{geometry}
\usepackage{booktabs,xcolor}
\usepackage[colorlinks=true,urlcolor=teal!65!black,citecolor=black,linkcolor=black]{hyperref}
\definecolor{sea}{gray}{0.48}
\definecolor{ink}{gray}{0.12}
\newcommand{\barx}[2]{\textcolor{#1}{\rule{#2pt}{7pt}}}

\title{\textbf{When One Sequence Stops}\\[4pt]
\Large Stopping Semantics and Batched Expert Computation\\ in Diffusion Language Model Serving}
\hypersetup{pdfauthor={Tugrahan Karakadioglu},pdftitle={When One Sequence Stops}}
\author{Tugrahan Karakadioglu\\[4pt]
\small SADC Department, Huawei Turkey R\&D Center, Istanbul, Türkiye\\[2pt]
\small\href{mailto:tugrahan.karakadioglu1@huawei.com}{\texttt{tugrahan.karakadioglu1@huawei.com}}}
\date{December 17, 2026}
\begin{document}
\maketitle
\begin{abstract}
In continuous batching, a server can change one request's answer simply by freezing another request that has finished. Such changes make evaluation runs hard to reproduce even when aggregate accuracy barely moves. In DiffusionGemma, freezing completed rows instead of continuing to update them changed the text of 16 out of 256 answers. Fixing the number of rows in each expert matrix multiplication eliminated the observed differences. Sensitivity to neighboring prompts also appeared in autoregressive models served over HTTP by vLLM. In separate direct engine calls, batch invariance raised mean Gemma 4 latency by about a third. A Nemotron case study shows why inspecting raw tokens matters. A shared exit left masks in more than half of the tested extraction prefixes, yet the change in exact-match accuracy was inconclusive. In a separate scheduler replay, refilling vacant slots preserved fixed-batch outputs even when they differed from solo decoding. To diagnose a discrepancy, inspect raw tokens before the end marker, repeat the original batch before changing its neighbors, and compare the scheduler against both fixed-batch and solo runs.
\end{abstract}

\section{Introduction}
A wrong answer may disappear when an engineer replays a failing request alone. Even a full evaluation can hide the change if gains on some questions offset losses on others. This matters when reproducing an evaluation, debugging a serving system or comparing a reinforcement learning rollout with a replay of the same prompt~\cite{r4}. We ask what happens to the other requests in a batch when one request finishes.

Each request occupies a row in the batch. A masked diffusion decoder such as LLaDA fills several token positions in parallel, using a mask to mark a position still awaiting a token~\cite{llada}. Block diffusion proceeds one block at a time, updating positions within each block together~\cite{block}. An end-of-sequence token (EOS) can therefore appear while earlier positions are still masked. We call the first update at which a row meets the decoder's stopping rule its \emph{first stop}.

Batching can change floating-point reduction order~\cite{tm}, motivating work on batch-invariant inference~\cite{r4,vllm}. In a mixture-of-experts (MoE) layer, requests share experts. Our question is how a stopping policy can trigger this dependence while the requests and their positions stay fixed. Continuing to update a completed row can change how many tokens reach each expert, altering the matrix products used for unfinished requests. We test this explanation by fixing the height of those products. We also use autoregressive models to test whether sensitivity to neighboring requests extends beyond diffusion decoding and persists with fused experts in vLLM.

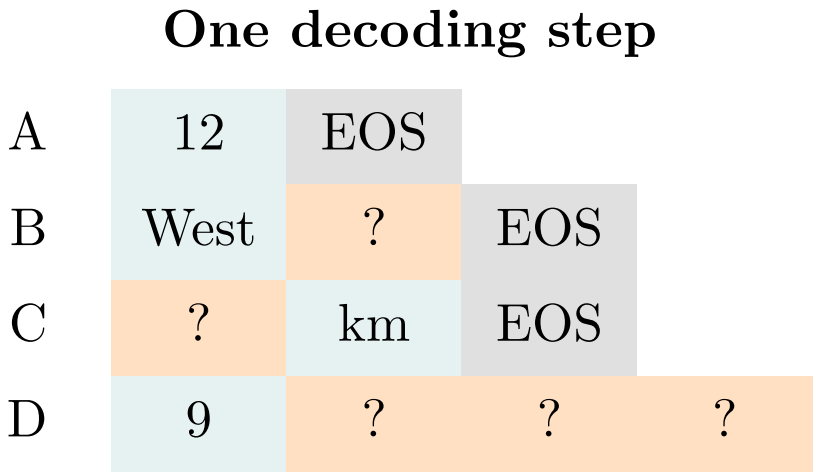
\begin{figure}[htbp]
\centering\small
\newcommand{\tok}[1]{\colorbox{teal!10}{\makebox[27pt]{\strut #1}}}
\newcommand{\gapx}{\colorbox{orange!24}{\makebox[27pt]{\strut ?}}}
\newcommand{\eosx}{\colorbox{black!12}{\makebox[27pt]{\strut EOS}}}
\begin{minipage}[c]{.43\linewidth}\centering
\textbf{One decoding step}\\[5pt]
\begin{tabular}{@{}rl@{}}
A & \tok{12}\eosx\\
B & \tok{West}\gapx\eosx\\
C & \gapx\tok{km}\eosx\\
D & \tok{9}\gapx\gapx\gapx
\end{tabular}
\end{minipage}\hfill
\begin{minipage}[c]{.54\linewidth}
\textbf{Keep decoding B, C and D}\\
Record A. Freeze its state or keep updating it. This choice can change expert workloads and thus the answers in other rows.\\[6pt]
\textbf{Exit the whole batch when A stops}\\
Return all rows now. B and C have gaps before EOS, and D still has gaps in its block.
\end{minipage}
\caption{Two decisions when A finishes. Question marks represent Nemotron masks. DiffusionGemma starts from random tokens~\cite{r6}. We check its text for incomplete thought markers, not masks. The same illustrative batch shows the distinction between updating a finished row (DiffusionGemma) and ending a shared loop (Nemotron).}\label{decisions}
\end{figure}

We use a Nemotron case study to distinguish this numerical effect from a shared exit that ends decoding for every row (Figure~\ref{decisions}). In one Nemotron run, the displayed answer was \emph{Passenger} rather than the reference \emph{Passenger volume}. Inspecting the raw tokens revealed a mask hidden by text decoding. This distinction matters when interpreting a changed answer. A scheduler may return an unfinished prefix, or it may produce a different but fully resolved sequence.

\subsection{Contributions}
\begin{enumerate}\setlength{\itemsep}{2pt}\setlength{\parsep}{0pt}
\item We connect a stopping decision to expert computation. In DiffusionGemma, freezing or advancing finished rows changes 41 of 256 first stopping steps and 16 texts, including three changes between numbers. Fixing expert matrix heights removes all of these differences.

\item In the fixed-width peer tests, only MoE checkpoints changed text when peers changed. Fixed-height expert products eliminated these differences in Gemma 4 and DiffusionGemma at latency costs of 7.7\% and 18.7\%, respectively. In the separate DiffusionGemma freeze experiment the increase was 29.1\%, including between-run variation.
\item We replay the same tokenized prompts in vLLM with fused experts. Replacing peers changes 17 of 128 answers for Qwen3.5 35B-A3B and six for Gemma 4, compared with one and zero on repeat. In direct Gemma 4 calls, batch invariance eliminates all six differences, changes 17 of 128 baseline answers and increases mean latency by 32.1\%.
\item We audit scheduling against two references. Agreement with a fixed batch can coexist with disagreement against single-request inference.
\end{enumerate}

\begin{table}[htbp]\centering\footnotesize
\textbf{Experiment guide}\par\smallskip TF denotes Transformers. Counts give questions per model or requests per arrival pattern.\par\medskip
\begin{tabular}{@{}p{.22\linewidth}p{.14\linewidth}rp{.22\linewidth}p{.26\linewidth}@{}}\toprule
Model & Interface & $N$ & Comparison & Main finding\\\midrule
DiffusionGemma & TF & 256 & Freeze vs.\ evolve & Tiling removed all 16 text differences.\\
Nemotron & Local code & 236 & Any vs.\ all ready & Waiting restored every reference prefix.\\
Seven models & TF + local decoder & 128 & Replace peers & Only MoE outputs varied.\\
Gemma 4, Qwen3.5, DiffusionGemma & vLLM & 128 & Replace vs.\ repeat & {\raggedright MoE answers varied more with new peers than on repeat. Dense HTTP repeats also varied.\par}\\
Nemotron & Local replay & 192 & Reuse vacant slots & Refill matched gated batches but differed from solo runs.\\\bottomrule
\end{tabular}\end{table}
\section{Setup and endpoints}\label{setup}
We record when each request first stops, which tokens it returns and whether the answer is correct. These measurements can disagree. For example, decoding can hide an unresolved mask. We therefore inspect token IDs before the first EOS, or the whole block if EOS is absent. A mask anywhere in this region makes the prefix incomplete. For complete prefixes we compare both the token IDs and the decoded text. A decoder evaluation is one forward pass that updates the generated block. Evaluation counts exclude prompt prefill.

We ask for a single number on GSM8K test questions~\cite{r1} and a short answer span on English XQuAD validation questions~\cite{r2}. For math, we trim whitespace and accept a complete decimal numeral with optional thousands separators. A value change requires two parseable, unequal numbers. An unparseable answer fails numeric scoring. For extraction, we lowercase the text and remove ASCII punctuation, English articles and extra whitespace before checking for an exact match.

\paragraph{Reading the paired comparisons.}
\emph{Text} and \emph{Stops} count pairs whose decoded strings or first stopping steps differ, respectively. \emph{Value} counts changes between two parseable numbers, while \emph{Repeat} counts text changes when we rerun the baseline. For DiffusionGemma, an \emph{incomplete thought marker} is a string starting with \verb!<|channel>thought! and containing no closing \verb!<channel|>!. One observed output was just \verb!<|channel>thought!. This is a property of the decoded string, distinct from an unresolved mask. \emph{Marker} counts changed text pairs with at least one such string. \emph{Total} counts individual strings meeting the rule across both conditions, including unchanged pairs.

We compare policies within each model using its own prompt format. To match tokenized input lengths, we use different XQuAD subsets for DiffusionGemma and Nemotron. For the interventions in Sections~\ref{freeze} and~\ref{stopping}, we form percentile intervals from 10,000 bootstrap samples of intact four-row batches.

All runs used NVIDIA A40 GPUs and BF16. The Transformers experiments used PyTorch 2.8.0 built for CUDA 12.8, driver 535.230.02 and Transformers 5.17.0. Section~\ref{vserve} describes the separate vLLM environment.

\section{How freezing a finished row affects its peers}\label{freeze}
\subsection{Recording each answer at its first stop}
We sampled 256 GSM8K questions after excluding 192 used in exploration. DiffusionGemma-26B-A4B-it~\cite{r6} generated one canvas (a working array of 256 token positions) per request in 64 batches of four, with a 48-step limit. Both policies record each answer at its first stop. They differ only in whether the completed row then stays frozen or continues to evolve until every row has stopped at least once.

\paragraph{Changes between numbers.}
Both outputs were parseable numbers on 198 questions. Three changed value. For example, on item 627 the frozen policy returned 46 and the evolving policy returned 44. The correct answer was 54. All three pairs were wrong under both policies, so exact-match accuracy missed every numerical change.

\paragraph{Markers and stopping.}
The other 13 changed texts involved an incomplete thought marker. In total, 16/256 texts changed (6.25\%, 95\% group-bootstrap interval 3.5--9.4\%) and 41/256 first stopping steps changed (16.0\%). Table~\ref{freezeResults} gives the paired differences by step limit and execution mode. Freeze yielded 146 correct answers and evolve yielded 147.

\paragraph{Randomness checks.}
We reset the seed for each paired Transformers run. The freeze experiment logged the default CUDA generator on device zero only. Its state hashes matched at every shared step. The second device was not logged in this experiment, so we cannot verify its state retrospectively. The peer experiment in Section~\ref{peertests} logged both devices.

\subsection{Fixing the size of expert computations}\label{tilemethod}
If a finished row continues to evolve, its tokens can be routed to different experts. This can change how many rows each expert processes. In a single-expert test on this runtime (Section~\ref{kernels}), changing only the row count altered the first projection for a fixed input row. To test this explanation, we replaced the Transformers grouped multiplication fallback with 128-row products for each expert. We pad partial tiles and keep only real outputs. The routing algorithm and external batch layout stay fixed. Attention and normalization remain unchanged.

At the same 48-step limit, fixed-height products reduced text differences from 16 to 0 and stopping differences from 41 to 0. Mean time per four-row call increased from 3.16 to 4.08 seconds (+29.1\%) in separate runs, so this estimate also includes between-run variation. Repeating the tiled frozen baseline reproduced all 256 texts and stopping steps (Table~\ref{freezeResults}).

\begin{table}[htbp]\centering\small
\caption{Freeze versus evolve on 256 questions. Total covers 512 outputs. Repeat reruns freeze. Section~\ref{setup} defines the endpoints.}\label{freezeResults}
\setlength{\tabcolsep}{4pt}\begin{tabular}{lrrrrrrr}\toprule
Intervention & Limit & Text & Value & Marker & Total & Stops & Repeat\\\midrule
Standard & 48 & 16 & 3 & 13 & 99 & 41 & 0\\
Standard & 96 & 18 & 2 & 16 & 90 & 38 & 0\\
Tiled & 48 & 0 & 0 & 0 & 110 & 0 & 0\\
\bottomrule\end{tabular}
\end{table}

\paragraph{What changed under tiling.}
Across the two policies, incomplete markers rose from 99/512 outputs under standard execution (53 frozen, 46 evolving) to 110/512 under tiling (55 in each arm). Matching each question and policy across implementations, 48 outputs gained a marker and 37 lost one. The net increase of 11 concerns a change of implementation. Within tiled execution, the two policies returned identical texts, including the same 55 incomplete markers in each arm. Agreement therefore does not imply better answers.

\subsection{Sensitivity to step limit, seed and task}
At 96 steps, 18 pairs differed in text, including two changes between numbers and 16 involving a marker. First stopping steps differed in 38 pairs. These runs also change the temperature schedule, as discussed in Section~\ref{peerbudget}.

On the first 48 math prompts, three seed schedules starting at 61000, 82000 and 93000 produced 1, 1 and 4 changed texts, respectively. Five distinct prompts changed at least once. None changed under all three schedules. Regrouping 48 English extraction prompts into pairs, fours and eights yielded no text changes. The small extraction sample and the use of a single canvas limit generalization to longer answers.

\section{Case study: What decoded text hides in Nemotron}\label{stopping}
Can a returned answer look complete while its token sequence still contains gaps? In the tested Nemotron-Labs-Diffusion-8B code~\cite{r5}, the inner loop of \texttt{generate} can exit as soon as one row has an EOS with no preceding masks. Another row may still have gaps before its own EOS. We patched one reduction at runtime so that this exit requires all rows to meet the condition. An early return can be useful under a strict latency budget. When callers expect a complete prefix, however, silently dropping unresolved positions makes the displayed answer an unreliable check of readiness.

For discovery we selected 16 groups of four English XQuAD questions with equal tokenized length within each group. We used greedy decoding, a 32-token block, threshold 0.9, thinking disabled and a 512-token budget.

For each target we replaced its three peers with copies of itself, preserving the batch shape and target position. With mixed peers, every group contained an incomplete prefix. The affected fraction was 36/64 (56.25\%, 95\% group-bootstrap interval 45.3–65.6\%). Requiring all rows to finish restored all 64 pre-EOS token sequences to the repeated-input reference.

For an independent check of the exit change, we held out the remaining 59 groups (236 questions disjoint from discovery). We generated one 32-token block per request and counted a block without EOS as complete only if every position was filled.

The shared exit affected raw prefixes more often than displayed answers. Masks remained in 140 of 236 prefixes (95\% group-bootstrap interval 54.7--64.0\%), yet only 92 displayed strings changed when we switched the exit rule. The paired accuracy interval included zero ($-1.3$ to $+5.9$ percentage points), despite 13 gains and eight losses.
 After the one-line change from an any-row to an all-row reduction, all 236 raw token sequences matched their repeated-input controls up to but excluding the first EOS, or through the entire block if EOS was absent. Appendix~\ref{app:rule} describes a retrospective diagnostic and a separate test on math questions.

\begin{table}[htbp]\centering\small
\caption{Held-out extraction results. All four requests return together, so mean latency equals batch time. Throughput includes incomplete returns.}\label{heldout}
\setlength{\tabcolsep}{4pt}\begin{tabular}{lrrrrr}\toprule
Exit & Incomplete & Correct & Evaluations & Mean ms & Requests/s\\\midrule
Any row &140/236&121/236&4.00&329.3&12.15\\
All rows &0/236&126/236&11.36&660.0&6.06\\\bottomrule
\end{tabular}
\end{table}

We timed both reductions twice per group after warm-up, reversing order on the second pass and alternating initial order. CUDA synchronization bracketed generation, including prefill. The evaluation counter excludes prefill. The latency increase is 100.4\% and throughput falls by 50.1\%. 
\paragraph{What the latency comparison measures.}
Both calls return the entire batch at once. The faster call sometimes returns unfinished answers, so the twofold cost measures the effect of waiting for all rows in this implementation. A scheduler can release each answer as soon as its own prefix is ready while other rows continue. Section~\ref{serving} evaluates this policy with a padded decoder, different requests and simulated arrivals. Those latencies include queueing and cannot estimate the cost of per-row release on these 236 questions.

\section{Peer effects at fixed batch shape}\label{peertests}
\subsection{Peer replacement at fixed shape}
We reuse the first 128 math prompts from the completed-row study. Here we replace the peers from the start of generation. Each paired comparison keeps the target question and its position fixed.

We partitioned the questions into eight sets of 16. Within each set, group $g$ and slot $j$ range from 0 to 3. Slot $j$ receives question $4g+j$ under assignment A and $4((g+j)\bmod 4)+j$ under B. Each target keeps its slot and receives three new peers. We repeated A for each checkpoint and intervention, preserving order, slot and width. All 1,792 repeated texts in Transformers matched A across 12 distinct configurations and two additional baseline runs. Each run reused the same 128 questions. We used seed $15000+b$ for set $b$ in seeded runs and verified matching CUDA random states on both DiffusionGemma devices at common steps.

Gemma 4 26B A4B and Qwen3.5 9B used greedy decoding with a 32-token cap. DiffusionGemma used its native sampler with one 256-token canvas and at most 48 updates. These three models used left padding to a common width per set within each tokenizer. Nemotron used independent prefill and one shared 32-token block with the padded decoder of Appendix~\ref{app:scheduling}. Three Nemotron outputs per assignment filled the block without EOS. No returned prefix contained unresolved masks.

We added Qwen3.5 4B and 35B-A3B under the same greedy protocol. The 9B checkpoint's FFN layout, dense model class and configuration distinguish it from the explicitly routed 35B-A3B~\cite{qw,qwd}. We also tested nanoDiff 50M SFT~\cite{nano} as a small dense diffusion control with GPT-2 tokenization, an instruction template, leading EOS padding and 16 deterministic updates committing two high-confidence tokens each. Its scale and training limit the comparison to sensitivity.

\begin{figure}[!ht]
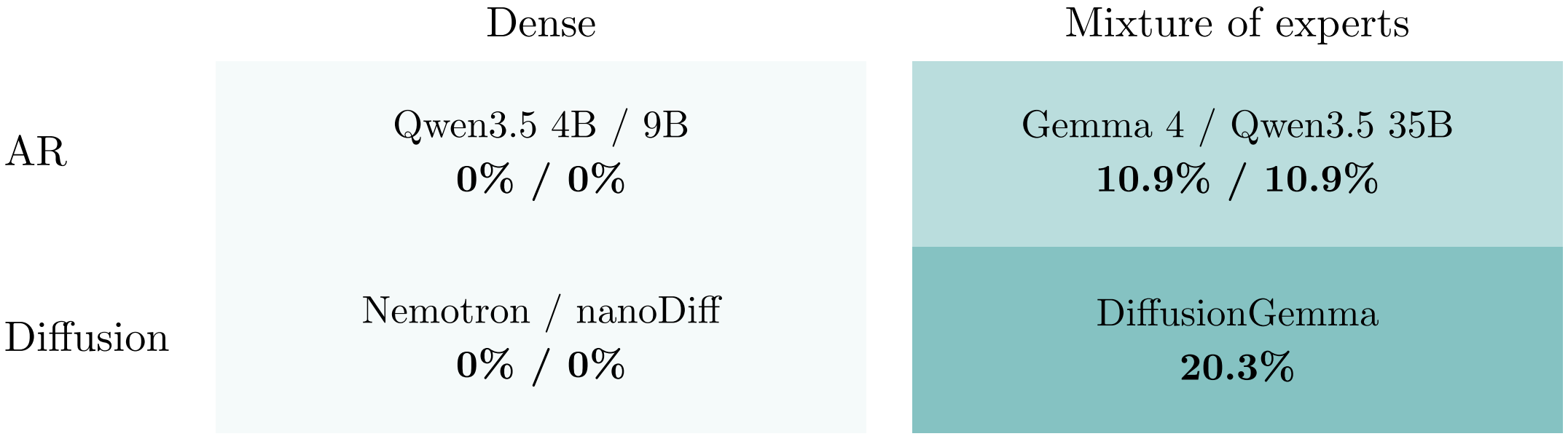

\centering
\newcommand{\cellx}[3]{\colorbox{teal!#1}{\parbox[c][42pt][c]{.35\linewidth}{\centering\small #2\\[2pt]\bfseries #3}}}
\begin{tabular}{@{}lcc@{}}
 & Dense & Mixture of experts\\[2pt]
AR & \cellx{4}{Qwen3.5 4B / 9B}{0\% / 0\%} & \cellx{27}{Gemma 4 / Qwen3.5 35B}{10.9\% / 10.9\%}\\[3pt]
Diffusion & \cellx{4}{Nemotron / nanoDiff}{0\% / 0\%} & \cellx{48}{DiffusionGemma}{20.3\%}
\end{tabular}
\caption{Percentage of text changes after replacing three peers. Each number represents one checkpoint and 128 paired questions. Darker shading indicates more changes. Repeating A changed no text for any of the seven checkpoints (128 comparisons each). Only one diffusion MoE was available.}
\end{figure}

Qwen3.5 35B-A3B changed 14/128 texts under peer replacement and 0/128 on repeating A. Both dense Qwen models reproduced all texts in both comparisons. This within-family comparison reduces variation in model lineage but leaves capacity, routing and device placement confounded. For the dense Nemotron decoder, replacing peers at fixed shape changed 0/128 texts. In an MoE layer, peer content alone can change the number of rows each expert processes even when the external shape stays fixed.

\begin{table}[!ht]
\centering\small
\caption{Peer replacement on 128 questions per model. Gains and losses track numeric correctness from A to B. Repeat reruns A. See Section~\ref{setup} for endpoints.}
\begin{tabular}{lrrrrrr}
\toprule
Model & Text & Value & Gains & Losses & Stops & Repeat\\\midrule
Gemma 4 &14&13&2&1&3&0\\
DiffusionGemma &26&6&5&8&59&0\\
Qwen3.5 35B-A3B &14&14&1&3&5&0\\
Qwen3.5 4B &0&0&0&0&0&0\\
nanoDiff 50M &0&0&0&0&0&0\\
Qwen3.5 9B &0&0&0&0&0&0\\
Nemotron Labs Diffusion &0&0&0&0&0&0\\
\bottomrule
\end{tabular}
\end{table}

\subsection{Why the endpoint matters}
The text-change rate was 20.3\% for DiffusionGemma and 10.9\% for Gemma 4. The paired difference was 9.4 percentage points (descriptive 95\% interval 2.3 to 16.4, resampling eight intact sets 10,000 times). We stripped whitespace and a complete leading empty thought marker in DiffusionGemma, retaining incomplete markers. Raw pre-EOS token comparisons gave the same disagreement counts.

\paragraph{Changes between numbers.}
On GSM8K item 878, both models returned the correct answer 5 under A and its repeat. Changing only the peers under B moved Gemma 4 to 4 and DiffusionGemma to 6. Across the 96 questions with parseable numbers under both assignments in both models, six DiffusionGemma values and seven Gemma 4 values changed. Because the outputs determine membership in this subset, these counts cannot rank architectures.

\paragraph{Other text changes.}
The other 20 DiffusionGemma differences paired a number with an incomplete thought marker. All 128 Gemma 4 pairs parsed. Thirteen changed value and one changed only the formatting, from 7 to 7.00.

\subsection{Where the trajectories separate}
For Gemma 4, the first different output token occurred at position 1 (the first generated token) in six cases, 2 in five, 3 in two and 13 in one. For DiffusionGemma the full argmax canvas diverged in 68 cases, including 30 at step one. A difference outside the visible prefix need not survive to the answer.

We also compared a single full-vocabulary vector at the first step. The maximum absolute difference across prompts and vocabulary was 8.59 for Gemma 4 at the next token and 5.81 for DiffusionGemma at the first canvas position before soft-capping, a smooth bound on logit magnitudes. Both changed scores on all 128 inputs. The top choice changed on six and zero, respectively. Qwen3.5 9B at the next token and Nemotron at the first masked position showed zero measured difference. These scores have different scales. An unchanged probe does not establish invariance elsewhere.

\subsection{Fixing expert matrix heights}\label{kernels}
A separate probe held an expert input row and weights fixed. Varying the number of rows changed that output at 601 of 1,017 tested heights for the first projection (gate and up) and at zero heights for the second (down). This localizes a source of sensitivity on this runtime. It does not identify the GPU kernel responsible for each changed answer.

We applied the 128-row intervention from Section~\ref{tilemethod} to Gemma 4 and DiffusionGemma. We alternated standard and tiled execution order across sets and assignments, evaluating the same 64 batches per condition. The intervention constrains expert products only. It provides no guarantee of determinism for the full model.

\begin{table}[htbp]\centering\small
\caption{Peer replacement with standard and fixed-height expert products. Changes are out of 128. Times are mean wall-clock milliseconds per four-row batch including input preparation, generation and instrumentation. Cost includes changed stopping times. Repeat gives A rerun text differences for standard / tiled execution.}
\begin{tabular}{lrrrrrr}\toprule
&\multicolumn{2}{c}{Text changes}&\multicolumn{2}{c}{Time (ms)}&&\\
Model & Standard & Tiled & Standard & Tiled & Cost & Repeat\\\midrule
Gemma 4 & 14 & 0 & 684 & 737 & +7.7\% & 0 / 0\\
DiffusionGemma & 26 & 0 & 3311 & 3931 & +18.7\% & 0 / 0\\\bottomrule
\end{tabular}
\end{table}

The standard runs reproduced the original counts. With fixed tiles neither model changed a returned text under peer replacement. Changing the implementation itself changed 28 of 256 Gemma 4 and 64 of 256 DiffusionGemma outputs across A and B. Agreement across compositions is distinct from equivalence to the original model.

In Gemma 4 we ran the expert computation separately for each prompt during prefill in all 30 expert layers, leaving attention and subsequent token decoding batched. All 14 peer-dependent text differences disappeared, as did the measured initial score differences. Repeating the modified A run changed 0/128 texts. The intervention itself changed 14 original A answers. This implicates the batched expert computation on this stack without identifying a unique kernel or guaranteeing a more accurate answer.

\subsection{Sensitivity to the denoising budget}\label{peerbudget}
\begin{table}[htbp]\centering\small
\caption{DiffusionGemma peer replacement on 128 questions. Total covers 256 outputs. Repeat reruns A. Section~\ref{setup} defines the endpoints.}\label{budgets}
\setlength{\tabcolsep}{4pt}\begin{tabular}{lrrrrrrr}\toprule
Intervention & Limit & Text & Value & Marker & Total & Stops & Repeat\\\midrule
Peers & 48 & 26 & 6 & 20 & 42 & 59 & 0\\
Peers & 96 & 17 & 1 & 16 & 58 & 57 & 0\\
Peers & 128 & 21 & 3 & 18 & 56 & 61 & 0\\
\bottomrule\end{tabular}
\end{table}

In Table~\ref{budgets}, incomplete markers accounted for 76.9\%, 94.1\% and 85.7\% of changed pairs at limits 48, 96 and 128. At 128 steps 22 raw prefixes differed, but only 21 decoded strings did. The peer effect persisted at both larger limits, without a monotone trend. The implementation scales sampling temperature by the current step divided by the configured budget. Changing the limit therefore changes the schedule as well as the available iterations. The latest first stops in the peer runs occurred at steps 16, 91 and 21, respectively. At the 48-step limit every row stopped by step 16. Thus the observed markers appeared before the step budget ran out.

\section{Peer replacement over HTTP with vLLM}\label{vserve}
Does changing the other prompts in a request affect the answer returned by a serving engine? We replayed the same 128 GSM8K questions through a local vLLM 0.33.0 OpenAI-compatible completions server. We verified the input token hashes and sent four prompts per HTTP call, waiting for all four responses before the next call. Each target retained its prompt and position while its three neighbors changed. We then repeated the original grouping to measure variation without a change of peers.

The autoregressive models used greedy decoding with a 32-token cap. The MoE models used fused Triton experts. Unlike the fixed-width tests, vLLM packs variable-length prompts, so changing peers can also change the total prefill length.

\begin{table}[htbp]\centering\small
\caption{Text changes over HTTP per 128 questions. Peer changes compare the original group (A) with new neighbors (B). Repeat changes compare A with its rerun.}\label{engine}
\begin{tabular}{lrr}\toprule
Model & Peer changes & Repeat changes\\\midrule
Gemma 4 & 6 & 0\\
Qwen3.5 35B-A3B & 17 & 1\\
Qwen3.5 4B & 8 & 6\\
Qwen3.5 9B & 5 & 4\\
DiffusionGemma (native) & 27 & 24\\
DiffusionGemma (zero temperature) & 27 & 31\\
\bottomrule\end{tabular}
\end{table}

\paragraph{Autoregressive models.}
Among autoregressive models, the two MoE checkpoints showed the clearest gap between peer and repeat changes (Table~\ref{engine}). All six Gemma 4 changes affected the numerical answer, and four involved questions that also changed in Transformers. Direct engine calls reproduced every HTTP text for Gemma 4 and Qwen3.5 35B-A3B across all three runs (Appendix~\ref{app:direct}).

Both dense models varied even with unchanged neighbors. Three of the five Qwen3.5 9B disagreements and three of the eight Qwen3.5 4B disagreements also occurred on repeat. We therefore cannot attribute all of these differences to peer replacement.

\paragraph{Diffusion sampling remains inconclusive.}
With new peers, 27 texts changed under each DiffusionGemma setting. Repeating the original groups changed 24 texts under the native schedule and 31 with both temperature bounds set to zero. We could not match the internal random states or initial canvases across HTTP calls.

\paragraph{What batch invariance costs.}
In a separate test using direct vLLM calls, enabling batch invariance removed all six Gemma 4 peer differences but changed 17 of 128 original answers. Mean time per four-prompt call rose from 453.4 to 599.0 ms (+32.1\%). This measures engine time from prefill through decoding and excludes HTTP overhead. Appendix~\ref{app:direct} gives the timing controls and full results.

\section{Which reference does a scheduler preserve?}\label{serving}
Once a request finishes, a server can reuse its slot while other requests continue. To test whether this changes their answers, we replayed the same 192 requests under different arrival patterns using a padded Nemotron decoder. Each row returned as soon as its own prefix was ready, avoiding the shared exit in Section~\ref{stopping}.

We compared two ways to admit new work. Refill preserves four slots, while compact gathers only active rows. Our gated reference waits for all four slots to empty before admitting new work. The solo reference runs each request alone without padding.

Across four additional arrival patterns at 8 requests/s, refill matched gated token for token on all 768 requests but differed from solo on 32. Compact differed from gated on 16 and from solo on 29. Thus, a scheduler that exactly reproduces a fixed batch can still change the answer a user sees when replaying a request alone. Appendix~\ref{app:scheduling} reports the workload design, all five policies, latency measurements and scoring details.

\section{Related work}
\textbf{Reproducibility.} Fang et al.~\cite{r3} measure sample-level changes under variations in diffusion inference, including batch size and precision. Detent~\cite{r4} addresses batch-dependent numerical behavior in serving. Asaria et al.~\cite{r7} instrument token commitment in DiffusionGemma. Our DiffusionGemma intervention varies what happens to a finished peer while recording each answer at its own first stop. This separates a change in trajectory from a shared decision to stop.

\textbf{Stopping and serving.} A comment on the LLaDA2 issue in Diffusers~\cite{r8} shows how freezing transfers for finished rows can leave masks that keep a batch-wide loop running after EOS. The Nemotron case here concerns work omitted before a prefix is ready. Amin et al.~\cite{r9} characterize diffusion serving on hardware. BlockServe~\cite{r10} uses block-level admission with a token budget. ChronoServe~\cite{r11} moves block transitions inside the GPU loop and reports exact decoding semantics. Our comparison asks which token sequence a scheduler reproduces. The local block controls do not benchmark either published engine.

\paragraph{Numerical execution.}
Thinking Machines Lab~\cite{tm} explains why floating-point reduction order can depend on batching. vLLM and SGLang expose controls for batch invariance or deterministic inference~\cite{vllm,sg}. The Megatron Core inference guide discusses batch-invariant inference for routed workloads~\cite{meg}. The fixed-height intervention changes only expert products in Transformers. We test the native vLLM kernels and its batch invariance option. We did not evaluate SGLang or Megatron Core.

\paragraph{Diffusion decoding.}
LLaDA and Dream study masked diffusion at language-model scale~\cite{llada,dream}. Block diffusion combines autoregressive block ordering with parallel updates inside a block~\cite{block}. Fast-dLLM and dKV-Cache investigate reuse and acceleration during iterative decoding~\cite{fast,dkv}. Reusing computation, deciding readiness and selecting a numerical execution shape are separate choices.

\section{Limitations}
\paragraph{Choice of reference.} In a separate comparison on the same workloads at 3 and 8 requests/s, gated and refill matched in all 768 comparisons across SDPA and eager attention. Against solo execution, 8 of 192 prompts differed under SDPA and 6 under eager attention. Changing the attention backend alone changed 18 of 192 solo prefixes. Agreement with a fixed batch therefore cannot certify single-request equivalence.

\paragraph{Workloads and models.} Short answers, a four-block cap and synthetic arrivals limit generalization. Longer outputs may amplify scheduling variance~\cite{r9}. The same questions recur across comparisons. The checkpoints differ in routing, prompting, sampling and prefill. With one diffusion MoE, a small nanoDiff control and one GPU family, we cannot isolate the effect of diffusion or generalize to other accelerators.

\paragraph{Runtime.} The 128-row intervention and its overheads apply to the Transformers fallback. The vLLM replay tests peer replacement with fused experts on the same GPU family. It does not isolate the kernel, reproduce the freeze intervention or benchmark the Nemotron scheduler. Packing, tensor parallelism, sampler behavior and software versions differ. Eager execution also excludes CUDA graph replay. The default mean latency on the second A40 pair was about 40\% higher than on the first (Table~\ref{costBI}). We therefore report the relative change within each pair as well as the pooled result.

\paragraph{Repeatability.} Identical text can conceal intermediate numerical changes. The bootstrap intervals describe variation across sampled groups. A single repeat can reveal instability, but cannot rule out rare differences across runs. The freeze experiment logged the random generator state only on device zero. We cannot verify agreement on the second GPU retrospectively.

\section{Conclusion}
In DiffusionGemma, freezing a finished row changed answers in other rows even though the batch membership stayed fixed. Fixing expert matrix heights eliminated those differences. In vLLM, Qwen3.5 35B-A3B and Gemma 4 changed more often with new peers than on repeat. In direct engine calls, batch invariance removed the observed Gemma 4 peer differences and raised mean latency by 32.1\%.

Invariance alone cannot establish correctness. Although both interventions eliminated the observed peer differences, tiling changed 64 of 256 DiffusionGemma outputs across the two peer assignments, and batch invariance changed 17 of 128 Gemma 4 baseline answers. Dense Qwen3.5 9B also varied in vLLM, so the architecture split depends on execution.

These findings suggest that evaluations of language model serving should inspect raw token sequences, include repeated runs under identical batch conditions, and distinguish agreement with fixed-batch execution from agreement with solo decoding. Accuracy and latency should be evaluated separately from output reproducibility.

\appendix\small\setlength{\parskip}{0pt}\setlength{\intextsep}{7pt}\renewcommand{\labelitemi}{$\bullet$}
\section{An offline diagnostic for incomplete prefixes}\label{app:rule}
{\interlinepenalty=10000 For each question i, we first generated a batch of four copies. We recorded the returned evaluation count $C_i$ and whether EOS appeared. We then ran the four different questions together at the same input shape. This is an offline diagnostic that requires reference generations. It does not predict completion time from the input prompt alone.\par}

Let $E_i$ indicate whether the repeated-input control emitted EOS. Estimate the mixed batch's exit count and flag unfinished rows by
\[
\widehat T =
\left\{\begin{array}{ll}
\min_{i:E_i=1} C_i & \mbox{if any control emitted EOS},\\
\max_i C_i & \mbox{otherwise},
\end{array}\right.
\qquad \widehat U_i = {\bf 1}\{C_i > \widehat T\}.
\]
The rule assumes readiness times transfer across peers. The earliest count alone produced two false alarms in a group with counts 6, 21, 3 and 6. The third control filled its block without EOS. The mixed batch continued to count 6. We revised the rule after seeing this XQuAD case and fixed it before the GSM8K test.

\begin{table}[htbp]
\centering\small
\caption{The last column counts exact pre-EOS matches to the repeated-input control after requiring all rows. Both the initial and revised rules fit all 96 validation cases. They remain indistinguishable on that sample.}
\medskip
\begin{tabular}{lrrrr}
\toprule
Dataset & Rows & Incomplete & False alarms / misses & Restored\\\midrule
XQuAD (rule development) &236&140&0 / 0&236/236\\
GSM8K (validation) &96&60&0 / 0&96/96\\
\bottomrule
\end{tabular}
\end{table}

We developed this diagnostic retrospectively on the extraction set of Section~\ref{stopping}. The shared-exit test itself inspected raw masks and compared prefixes directly, without using the diagnostic.

The GSM8K validation questions came from neither half of the exploration set. We excluded both 96-question draws and the 256-question freeze sample, shuffled the remaining 871 indices with seed 85321 and grouped prompts of equal token length in fours. We kept groups with four distinct initial 60-token sequences, shuffled the groups with seed 7121 and took the first 24. These 96 questions could not distinguish the two rules.

\section{Scheduler replay on Nemotron}\label{app:scheduling}
Eight disjoint workloads each contain ten GSM8K questions, ten English XQuAD questions and four synthetic Python requests. We excluded a 24-request development set. Some prompts may overlap earlier non-serving tests. Each workload starts with one arrival, followed by 23 exponential gaps at a target rate of 3 or 8 requests/s. In a burst all 24 arrive together.

Latency spans scheduled arrival to host receipt, including queueing and prefill but excluding network and tokenization time. We measure computation and advance the clock through idle gaps. Each A40 replays two workloads with all five policies in randomized order after warm-up. We use greedy Nemotron decoding and PyTorch scaled dot-product attention (SDPA).

\subsection{Execution and controls}
We reserve $B=4$ slots with $H=384$ context positions. A prefix of length $L$ occupies columns $H-L$ through $H-1$. Each query sees that prefix and all 32 block positions. Rotary positions start at $L$. Let $e$ be the first EOS index, or 32 if absent. A block is ready when all positions below $e$ are unmasked. Without EOS, a ready block extends the prefix until the four-block limit. The implementation supplies an explicit attention mask for padded keys and releases finished answers immediately.

We compare five policies for admitting work and handling vacant slots.
\begin{itemize}\setlength{\itemsep}{1pt}\setlength{\parsep}{0pt}
\item \textbf{Gated} waits until all four slots are empty before admitting the next batch.
\item \textbf{Refill} admits requests on every pass while keeping four rows.
\item \textbf{Compact} admits requests on every pass and gathers only active rows and their cache entries.
\item \textbf{Block-4} admits work at synchronized block boundaries and returns completed answers immediately.
\item \textbf{Budget} uses the same boundaries with shortest-first admission and variable padding. Each microbatch fits within 1,664 positions, four times the fixed width of 416.
\end{itemize}
The budget policy adapts~\cite{r10} locally by rebuilding cache tensors without the specialized kernels or profiling. Its cap constrains tensor dimensions, not total GPU memory.

\begin{table}[htbp]
\centering\small
\caption{Latency in milliseconds per request. Each cell uses 192 observations. The pooled p95 is the 183rd ordered value. These original workloads include final drain. We compute differences before rounding the displayed means.}
\medskip
\begin{tabular}{lrrrrrr}
\toprule
&\multicolumn{2}{c}{3 requests/s}&\multicolumn{2}{c}{8 requests/s}&\multicolumn{2}{c}{Burst}\\
\cmidrule(lr){2-3}\cmidrule(lr){4-5}\cmidrule(lr){6-7}
Policy & Mean & p95 & Mean & p95 & Mean & p95\\\midrule
Gated &673&1380&1426&2712&2284&4106\\
Compact &432&848&850&1643&1853&3263\\
Block-4 &694&1531&1495&2948&2345&4254\\
Budget &596&1201&1343&3152&2286&4116\\
Refill &461&866&862&1671&1852&3273\\
\bottomrule
\end{tabular}
\end{table}

On the original workloads, compact reduced mean latency relative to refill by 28.26 ms at 3 requests/s and 12.30 ms at 8 requests/s. In the burst, refill was faster by 0.69 ms. Compact differed from gated on 8, 4 and 1 requests, respectively (13/576 overall), and from solo on 4, 6 and 7. Refill matched gated throughout and differed from solo on 8 requests per load. All 2,880 responses reached EOS with complete prefixes.

At 8 requests/s, mean queueing time was 1,005 ms for gated and 369 ms for refill. The 636 ms reduction exceeded the 563 ms end-to-end saving because time in service increased.

\subsection{Does the result survive changes in arrival times?}
We selected compact as the closest latency competitor to refill and retained gated as the fixed-shape reference. We held the prompt order and device assignment fixed. Seed $12300+100b+j$ controls interarrival times for workload $j=0,\ldots,7$ and pattern $b=0,\ldots,4$. Pattern 0 repeats the original 8 requests/s run. The four new patterns form the comparison. Policy order was randomized separately.

\begin{table}[htbp]
\centering\small
\caption{Mean latency in ms. Bars start at zero. Positive gaps favor compact. Gaps are calculated before rounding.}
\begin{tabular}{lrrrl}
\toprule
Pattern & Gated & Compact & Refill & Refill minus compact (ms)\\\midrule
1 &1171.2&649.9&662.4 & \barx{sea}{74.7} 12.5\\
2 &1152.0&645.5&659.3 & \barx{sea}{83.2} 13.9\\
3 &1163.8&653.7&673.5 & \barx{sea}{118.6} 19.8\\
4 &1212.9&691.4&701.5 & \barx{sea}{61.0} 10.2\\
\bottomrule
\end{tabular}

\end{table}

With the original arrivals, each policy reproduced all 192 of its previous token sequences. Across the four new patterns, gated, compact and refill averaged 1,175, 660 and 674 ms. Compact beat refill in 29 of 32 paired runs. Its mean advantage was 14.1 ms (2.1\% of refill latency, descriptive 95\% interval 10.6 to 17.6 ms). We averaged the four paired differences within each workload before resampling eight workloads 10,000 times. Absolute latencies changed substantially with arrivals.

\subsection{Output stability depends on the reference}
Across the four additional arrival patterns at 8 requests/s, refill matched gated on all $4 \times 192 = 768$ requests. Compact differed from gated on 16/768, spanning seven distinct prompts. These counts exclude the original workloads and their same-seed replay. Compact and refill disagreed with solo decoding at similar rates (29 and 32 of 768). Of 14 math or span disagreements, 11 missed exact match under both policies. The three gains for compact came from one GSM8K item (512), where 1200 became the reference answer 120. No exact match was lost. Two code changes affected only trailing whitespace. These observations support a reproducibility claim. They do not establish an accuracy advantage.

Math scoring compares the stripped answer without commas. Code differences were inspected as text. Repeated observations of one prompt are dependent. The interval above describes eight workloads sharing four devices and does not quantify variation across GPU families.
\section{vLLM replay details and direct engine controls}\label{app:direct}
\paragraph{What the interface comparison tests.}
An HTTP request can carry four prompts without guaranteeing that the server schedules them in the same iteration. To check how much the results depend on the HTTP interface, we passed each group of four tokenized prompts to a single \texttt{LLM.generate} call. This removes the HTTP layer while retaining the engine scheduler. Neither interface fixes internal matrix shapes.

\paragraph{Execution settings.}
We used PyTorch 2.14.0, CUDA 13.0 compatibility libraries, Transformers 5.20.2, eager execution, a 1,024-token context, at most four sequences and no prefix caching. The Gemma models and Qwen3.5 35B-A3B used two-way tensor parallelism. Dense Qwen models used one GPU. Startup logs identified the Triton unquantized MoE backend, which runs fused expert operations on unquantized weights. Autoregressive calls used greedy decoding, seed $15000+b$ and a 32-token cap. We disabled the FlashInfer sampler for autoregressive runs. We apply the same text normalization as in the original tests.

\paragraph{Full HTTP results.}
The diffusion endpoint rejected per-request seeds and temperatures. We ran one 256-token canvas with a 48-step limit using the checkpoint schedule (0.8 to 0.4) and a separate configuration with both temperature bounds set to zero. With native sampling, 27 texts changed after replacing peers and 24 changed on repeat. Fourteen questions belonged to both sets. Each comparison included eight changes between numbers. Setting both bounds to zero gave 27 changes against 31 on repeat. Neither run establishes an isolated peer effect. We could not match the internal random states or canvas initialization across these HTTP calls.
\begin{table}[htbp]\centering\small
\caption{HTTP results underlying Table~\ref{engine}. Value counts unequal numeric answers. Correct counts numeric matches in A, B and the repeat of A (R).}\label{httpdetail}
\begin{tabular}{llrrrr}\toprule
Model & Decoding & Text & Value & Repeat & Correct (A/B/R)\\\midrule
Gemma 4 & Greedy & 6 & 6 & 0 & 64/65/64\\
Qwen3.5 35B-A3B & Greedy & 17 & 17 & 1 & 58/57/58\\
Qwen3.5 4B & Greedy & 8 & 8 & 6 & 24/23/24\\
Qwen3.5 9B & Greedy & 5 & 5 & 4 & 37/36/36\\
DiffusionGemma & Native & 27 & 8 & 24 & 77/71/79\\
DiffusionGemma & Zero & 27 & 15 & 31 & 65/66/68\\
\bottomrule\end{tabular}
\par\smallskip\begin{minipage}{.97\linewidth}\footnotesize
The autoregressive scores measure greedy, number-only answers under a 32-token cap. All four capped Qwen3.5 4B outputs are included. We did not vary the cap or prompting to explain the low dense Qwen scores, so these counts should not be read as general GSM8K benchmarks.
\end{minipage}
\end{table}

\paragraph{Agreement across interfaces.}
For both Gemma 4 and Qwen3.5 35B-A3B, all 384 texts per model matched across interfaces under default execution (A, B and the repeat of A). Qwen3.5 9B differed on seven of 384 texts. Its direct calls changed three numerical answers with new peers and none on repeat, compared with five and four over HTTP (Tables~\ref{engine} and~\ref{directrows}).

\begin{table}[htbp]\centering\small
\caption{Direct engine calls on the same 128 questions per model. Default and batch-invariant (BI) modes use the endpoints in Table~\ref{engine}.}\label{directrows}
\begin{tabular}{llrrrr}\toprule
Model & Mode & Text & Value & Repeat & Correct (A/B/R)\\\midrule
Gemma 4 & Default & 6 & 6 & 0 & 64/65/64\\
Gemma 4 & BI & 0 & 0 & 0 & 65/65/65\\
Qwen3.5 35B-A3B & Default & 17 & 17 & 1 & 58/57/58\\
Qwen3.5 9B & Default & 3 & 3 & 0 & 36/36/36\\
\bottomrule\end{tabular}
\end{table}

\paragraph{Batch invariance.}
We enabled \texttt{VLLM\_BATCH\_INVARIANT=1} for Gemma 4 on the same GPU pair as the default comparison. This engine-wide setting differs from the 128-row expert intervention. This build rejected BI for the Gated DeltaNet (GDN) attention backend in Qwen3.5 9B and 35B-A3B.

\paragraph{Cost of batch invariance.}
Batch invariance increased latency on both GPU pairs, including when we restricted the comparison to calls with matching output lengths (Table~\ref{costBI}). The pairs ran concurrently in opposite mode orders. Each mode started in a fresh process with eight warm-up calls followed by 64 timed calls across A and B. All 1,024 outputs matched the corresponding direct runs token for token. We timed blocking \texttt{LLM.generate} calls from prefill through decoding, excluding startup and prompt preparation. The comparison captures the cost of switching the entire engine mode.

\begin{table}[htbp]\centering\small
\caption{Gemma 4 mean latency in ms per four-prompt call. Each pair of A40s ran both modes. The last row retains calls with equal output lengths in all four slots across modes.}\label{costBI}
\begin{tabular}{lrrrr}\toprule
Comparison & Calls per mode & Default & BI & Change\\\midrule
Pair 1 (default first) &64&378.0&509.2&+34.7\%\\
Pair 2 (BI first) &64&528.8&688.9&+30.3\%\\
Both pairs &128&453.4&599.0&+32.1\%\\
Matched lengths &104&438.7&563.1&+28.4\%\\\bottomrule
\end{tabular}
\end{table}
\end{document}